\documentclass[sn-mathphys-num]{sn-jnl}

\usepackage{arabtex}
\usepackage{utf8}
\setcode{utf8}

\usepackage[utf8]{inputenc} 
\usepackage[T1]{fontenc}    

\usepackage{hyperref}       
\usepackage{url}            
\usepackage{booktabs}       
\usepackage{amsfonts}       
\usepackage{nicefrac}       
\usepackage{microtype}      
\usepackage{float}          
\usepackage{fancyhdr}       
\usepackage{graphicx}       

\usepackage{amsmath}
\usepackage{graphicx}
\usepackage{natbib}
\usepackage{hyperref} 
\usepackage{tabularx}
\usepackage{multirow}
\usepackage{makecell}
\usepackage{array}
\usepackage{xcolor}

\begin{document}

\renewcommand{\arraystretch}{1.5} 


\title[AutoG2P]{AutoG2P: Efficient and Automated Sentence-Level Grapheme-to-Phoneme Annotation for Low-Resource Languages with Persian as a Case Study}

\author[1]{\fnm{Mehrdad} \sur{Naderi}}\email{mehrdad.naderi@partdp.ai}

\author[1]{\fnm{Mohammadreza} \sur{Molavi}}\email{mohammadreza.molavi@partdp.ai}

\author[1]{\fnm{Mohammadsadegh} \sur{Safari}}\email{mohammadsadeq.safari@partdp.ai}

\author*[2]{\fnm{Hossein} \sur{Zeinali}}\email{hzeinali@aut.ac.ir}

\affil[1]{\orgdiv{Speech Processing Group}, \orgname{Part AI Research Center}, \orgaddress{\city{Tehran}, \country{Iran}}}

\affil[2]{\orgdiv{Department of Computer Engineering}, \orgname{Amirkabir University of Technology}, \orgaddress{\city{Tehran}, \country{Iran}}}

\abstract{

The Grapheme-to-Phoneme (G2P) conversion task, which entails transforming a written text into its corresponding phonemic representation, is integral to enhancing the performance of Text-to-Speech (TTS) and Automatic Speech Recognition (ASR) systems. Despite significant progress in G2P methodologies for high-resource languages, this task remains a considerable challenge for low-resource languages, such as Persian, which possess distinct linguistic characteristics. Persian presents several complexities, including disparities between formal and informal language registers, the prevalence of homographs, the positioning of the Kasre Ezafe, and inconsistent use of the half-space character. These features undermine the effectiveness of traditional lexicon-based and rule-based G2P methods, underscoring the necessity for more robust, context-aware approaches.

This study introduces a novel framework for automatically generating sentence-level G2P data by leveraging paired speech and grapheme inputs. The proposed methodology involves converting speech into phonemic sequences, applying quality-based filtering to refine the output, and constructing a high-quality phonemic corpus. The resulting dataset is employed to train an end-to-end G2P model designed to address Persian’s specific linguistic challenges without reliance on supplementary modules. Experimental evaluations demonstrate the efficacy of the proposed approach in resolving the intricacies of Persian G2P conversion, delivering accurate and efficient phonemic representations. This research offers a scalable G2P solution for low-resource languages with significant implications for advancing TTS and ASR technologies.

}


\keywords{Grapheme-to-Phoneme Conversion, Low-Resource Languages, Homograph Disambiguation, Kasre Ezafe Detection, Sentence-Level G2P}

\maketitle

\section{Introduction}
\label{sec:introduction}


The G2P task entails the conversion of written text (graphemes) into corresponding phonemic representations, a critical component in applications such as TTS and ASR systems. Accurate phonemic transcriptions significantly enhance system performance. While substantial advancements have been made in G2P methodologies for high-resource languages like English, the task remains considerably more complex for low-resource languages or those with distinctive linguistic characteristics, such as Persian, Arabic, Turkish, and Russian.


A common challenge in G2P conversion across languages is the resolution of homographs—words with identical spellings but varying pronunciations depending on context—and the handling of out-of-vocabulary (OOV) words, which are absent from training lexicons. These issues are especially pronounced in Persian due to the divergence between formal and informal language registers. This disparity exacerbates the proliferation of homographs, as variations in word usage and spelling between the two forms introduce additional layers of complexity to G2P conversion.


Persian also presents unique linguistic challenges. One significant issue is the placement of Kasre Ezafe, a short vowel (``e'' or ``ye'') that serves as a connector between words, influencing both pronunciation and semantic interpretation. Proper placement of Kasre Ezafe is crucial for generating accurate phonemic sequences. A second challenge arises from the inconsistent application of the half-space character, a special separator used within compound words. Its variability—ranging from omission to inconsistent use—further complicates phonemic representation and increases the frequency of homographs. These challenges undermine the efficacy of traditional lexicon-based TTS models, as discrepancies in half-space usage hinder accurate word matching in lexicons. Combined with Persian’s rich orthographic system, these issues necessitate the development of robust G2P solutions.


Traditional G2P methods, which primarily rely on lexicons or rule-based approaches, struggle to address the intricacies of Persian’s linguistic structure and inter-word dependencies. Effective G2P conversion in Persian thus requires a sentence-level approach, where contextual information can resolve ambiguities such as Kasre Ezafe placement and homograph disambiguation. However, generating sentence-level G2P datasets is resource-intensive and laborious, posing a significant barrier to progress.


To address these limitations, we propose a novel framework for automatic G2P data generation, termed AutoG2P. This approach capitalizes on the availability of paired speech and text (grapheme) data, commonly used for ASR training, to create high-quality phonemic datasets. In cases where paired data is unavailable, forced alignment techniques are employed to align existing speech recordings with their transcriptions, generating new (speech, text) pairs.


The proposed framework trains two transformer-based models: one to generate phonemes directly from speech and another to generate graphemes from speech. These models facilitate the efficient production of phonemic sequences from speech inputs. Subsequently, the generated phonemic sequences are evaluated against ground-truth grapheme sequences using predefined quality filters and thresholds. A post-processing step further refines the phonemic outputs by addressing frequent errors. Samples meeting quality criteria are incorporated into the dataset, yielding high-accuracy phonemic data capable of resolving Kasre Ezafe and homograph challenges. The resultant corpus is used to train an end-to-end G2P model that requires no auxiliary modules, efficiently addresses Persian’s linguistic complexities, and delivers rapid and accurate G2P conversion.


The remainder of this paper is structured as follows: Section~\ref{sec:related-works} reviews related work, Section~\ref{sec:method} details the proposed methodology, Section~\ref{sec:experiments} presents the experimental setup and results, and Section~\ref{sec:conclusions} concludes the study while suggesting directions for future research.

\section{Related Works}
\label{sec:related-works}


G2P conversion has been extensively studied through various methodologies, each designed to address the distinct linguistic challenges posed by different languages. Among the most prominent approaches are data-driven methods~\cite{yolchuyeva2020transformer_data_driven, rao2015grapheme_data_driven, yolchuyeva2019grapheme_data_driven, yao2015sequence_data_driven, rezaei2022multi_data_driven}, which rely on large datasets to train machine learning models. In English, G2P systems have traditionally leveraged extensive word-level lexicons such as NetTalk~\cite{sejnowski1988nettalk} and CMUDict\footnote{This dataset partition was used in S. Chen, ``Conditional and Joint Models for Grapheme-to-Phoneme Conversion,'' in EUROSPEECH, 2003.}, providing detailed mappings between grapheme and phoneme representations. These lexicons, covering the majority of words, leave only a small subset as OOV words. Machine learning models such as LSTM~\cite{rao2015grapheme_data_driven} and Transformers~\cite{yolchuyeva2020transformer_data_driven} have been trained on large, curated datasets to address OOV cases. Owing to the relatively low proportion of OOV words and the high quality of these lexicons, such models can effectively predict pronunciations for most OOV cases, with errors confined to a minimal subset. The combination of lexicon-based mappings and supplementary model training has yielded robust results in English G2P tasks.


In contrast, G2P conversion for languages such as Persian presents unique challenges. These include homographs, context-sensitive pronunciation phenomena like Kasre Ezafe, inconsistent half-space usage, and significant variability between formal and informal language forms. Persian’s rich morphology and frequent homographs exacerbate these challenges, while lexicon coverage is considerably smaller compared to English. Addressing these complexities necessitates context-aware data to resolve ambiguities, predict Kasre Ezafe, and accommodate the linguistic variability inherent in Persian. Contextual information enables G2P systems to mitigate these challenges and improve prediction accuracy.


Rule-based methods, which employ deterministic linguistic rules for G2P conversion~\cite{klosowski2022rule_rule_based, basu2009grapheme_rule_based, chalamandaris2005rule_rule_based}, have also been explored. While effective for languages with regular orthographic and phonological patterns, rule-based approaches struggle to handle irregularities and exceptions. Persian-specific challenges, such as Kasre Ezafe prediction and homograph disambiguation, often remain unaddressed. Furthermore, the rigidity of rule-based methods frequently introduces errors, limiting their applicability to languages with complex or unpredictable phonological behaviors.


To overcome the limitations of both data-driven and rule-based approaches, hybrid methodologies have been developed, integrating elements of both strategies~\cite{kheang2014novel_combined, sar2019applying_combined, cherifi2021arabic_combined, suyanto2014nearest_combined, novak2016phonetisaurus_combined}. Some of these approaches utilize frameworks such as Weighted Finite State Transducers (WFSTs)~\cite{novak2016phonetisaurus_combined, kheang2014novel_combined} to combine linguistic knowledge with the scalability of machine learning models. This integration has proven effective in improving the accuracy and robustness of G2P systems, particularly for languages with intricate orthographic and phonological structures.


A notable challenge arises in languages where pronunciation is influenced by the context of surrounding words. In English, words are typically processed independently, as their pronunciation is unaffected by neighboring words~\cite{cherifi2021arabic_combined}. However, in languages like Persian and Arabic, pronunciation can vary based on adjacent words, significantly complicating the G2P task~\cite{rezaei2022multi_data_driven}. This interdependence requires models to consider individual words and their broader linguistic context.


While most existing studies focus on word-level G2P, some have explored innovative directions. For instance,~\cite{ribeiro2023improving_phone_recongnition} proposed leveraging phone recognition to enhance G2P performance. In their work, the output of a G2P model was used to train a phone recognition system, which subsequently generated additional data for retraining the G2P model. However, this approach primarily targeted word-level tasks and did not address context-sensitive phenomena, such as Kasre Ezafe, which are critical for Persian.


The challenges outlined above underscore the necessity of sentence-level G2P models, particularly for languages like Persian. In the following section, we introduce a novel approach that integrates a robust phone recognition module with carefully designed linguistic rules to generate accurate sentence-level G2P data. This methodology accommodates formal and informal Persian, effectively addressing the language's complexities. By training on this enriched dataset, our model aims to advance G2P conversion beyond traditional word-level approaches, providing a comprehensive solution to the unique challenges of Persian G2P tasks.

\section{The Proposed Method}
\label{sec:method}


The proposed framework establishes a systematic methodology for generating high-quality datasets tailored to G2P conversion tasks. It integrates phone recognition models, grapheme-phoneme alignment mechanisms, and rule-based preprocessing strategies to address complex linguistic challenges. Central to the framework are two phone recognition models: one for mapping speech to grapheme sequences and another for mapping speech to phoneme sequences. These models ensure precise mappings from spoken input to written and phonemic forms, providing a robust foundation for accurate G2P conversion. For Persian, specific rules address unique linguistic features such as Kasre Ezafe and homograph disambiguation, while general principles, such as one-to-one alignment, enhance adaptability to other languages. Iterative refinements further improve dataset accuracy, enabling reliable and scalable G2P applications.

\subsection{Phone Recognition}

\begin{figure}[b]
  \centering
  \includegraphics[width=\textwidth]{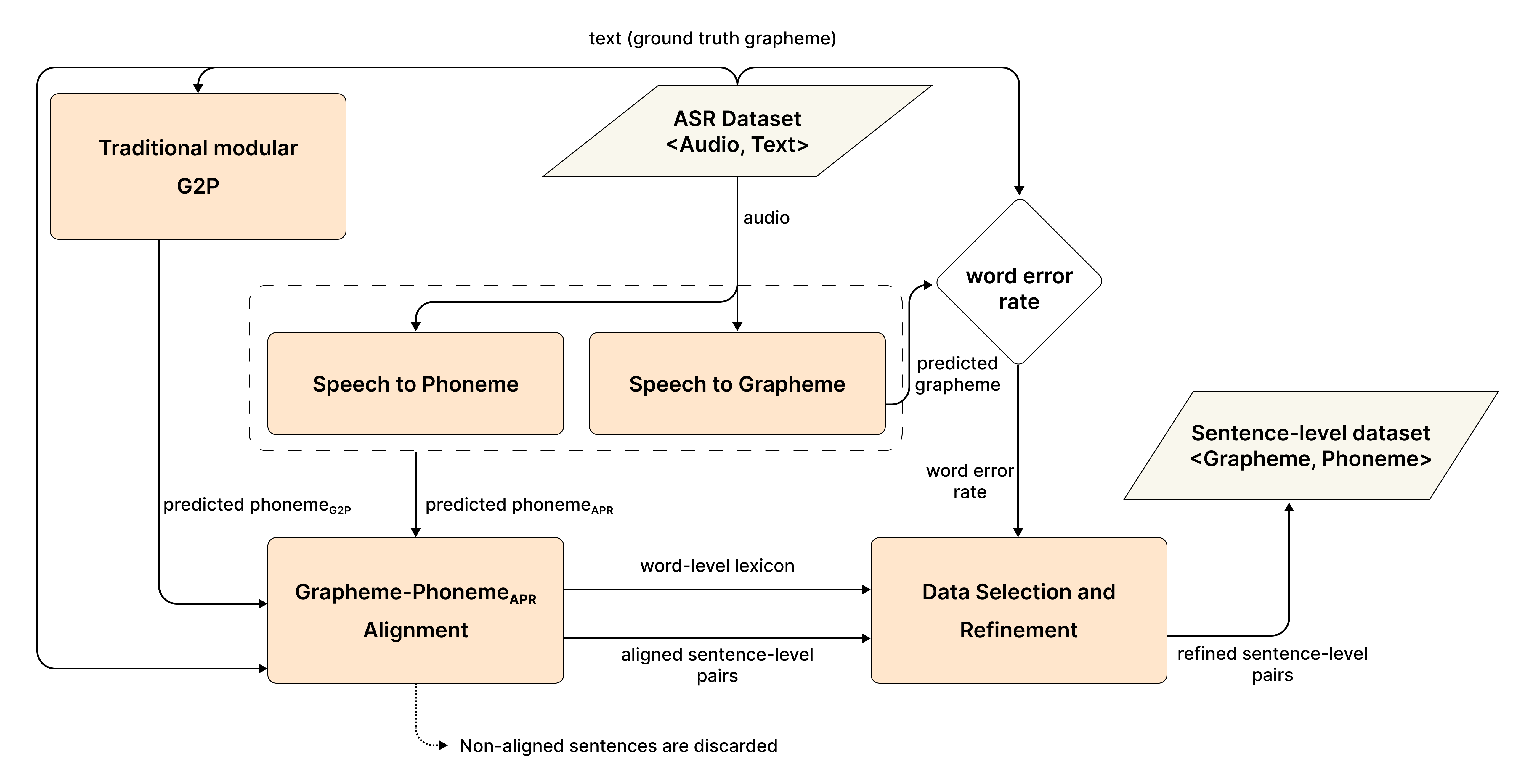}
  \caption{Structure of the proposed model for automatic conversion of graphemes to phonemes.}
  \label{fig:auto_g2p}
\end{figure}

As illustrated in Figure~\ref{fig:auto_g2p}, the framework employs a phone recognition module comprising two models: a speech-to-grapheme model and a speech-to-phoneme model. Both models are trained using the Fast Conformer architecture~\cite{rekesh2023fast}, designed for ASR. The speech-to-grapheme model transcribes input speech into graphemes, while the speech-to-phoneme model generates corresponding phonemic sequences. Together, these models lay the groundwork for subsequent processing stages.


Due to potential inaccuracies in phoneme predictions, it is crucial to align phoneme sequences with their corresponding grapheme sequences. This alignment facilitates the refinement of phonemes by leveraging grapheme context. The ground truth text is aligned with the predicted phoneme sequence, enabling adjustments that minimize errors and enhance phonemic accuracy.

\subsection{G2P Alignment}


To ensure robust alignment between ground truth text and phoneme sequences predicted by the speech-to-phoneme model, a dedicated G2P module is integrated. This module, trained on a comprehensive Persian lexicon, addresses the complexities of Persian, including OOV words, Kasre Ezafe, and homographs.


The G2P module incorporates several components. An OOV-handling submodule employs an encoder-decoder model to generate phonemes for lexicon-absent words by learning graphemic patterns and linguistic structures. A Kasre Ezafe prediction submodule uses a classifier model to identify and represent the Kasre Ezafe based on sentence context. Similarly, a homograph disambiguation submodule applies a classifier model to determine the appropriate pronunciation of homographs based on their surrounding context.


For each sentence, the framework generates four key components: ground truth text, the phoneme sequence from the modular G2P, the phoneme sequence from the speech-to-phoneme recognition model, and the grapheme sequence from the speech-to-grapheme recognition model. The G2P module ensures a one-to-one alignment between input graphemes and their phonemic counterparts, facilitating accurate mapping.


The next step aligns phonemes generated by the G2P module with those predicted by the phone recognition models. A word-level edit distance algorithm is employed to compare phoneme sequences. Identical words in both sequences serve as anchors, aligning these portions directly. These anchors are then used to segment the sentence into aligned and non-aligned parts. For non-aligned segments, alignment rules are applied to resolve discrepancies:






\begin{enumerate}

\item \textbf{Equal Word Count Alignment}: If the word count in non-aligned segments from the reference (G2P output) matches the hypothesis (phone recognition output), the segments are aligned directly. 

\item \textbf{Handling Stuck Words}: In Persian, two consecutive words may erroneously appear merged due to the absence of a space, causing mismatched word counts. Permutations of the hypothesis segment are then compared to the reference, preserving word order until equal segment lengths are achieved.

\item \textbf{Substring Matching for Extra Words}: If the reference contains more words than the hypothesis, substrings of the hypothesis are matched with reference words. The longest matching sequence is aligned, preserving the word order in the hypothesis.

\end{enumerate}


These rules enable sentence-level alignment between the grapheme ground truth and the phoneme sequences from phone recognition models. Any remaining unmapped words are identified, and sentences containing such words are discarded. For sentences that pass alignment, additional filtering is applied to refine or exclude specific grapheme-phoneme pairs before incorporation into the dataset. These final steps ensure the dataset's reliability and quality.

\subsection{Post-Alignment Refinement Rules}
\label{subsec:refinement_section}


Following the establishment of sentence-level alignment, where each grapheme word is mapped to its corresponding phoneme word, an iterative process is conducted across all sentence pairs to identify and quantify the occurrences of each grapheme-to-phoneme mapping. During this analysis, various mapping scenarios are observed:

\begin{itemize}

  

  \item \textbf{One-to-One Mapping}: In this scenario, each grapheme is uniquely associated with a single phoneme. This represents the ideal case, where the mapping process is both direct and unambiguous.

  \item \textbf{One-to-Many Mapping}: This scenario arises when a single grapheme is associated with multiple phonemes. Such instances may result from homographs, inaccuracies introduced by the phone recognition process, or linguistic constructs such as Kasre Ezafe. While many of these cases are mitigated through predefined written rules, some anomalies persist due to unresolved complexities.
  
\end{itemize}


At this stage, the G2P mapping is represented as a one-to-many dictionary. To enable precise refinement and correction tasks, constructing a one-to-one lexicon is essential. This lexicon allows for more accurate phoneme substitutions during sentence-level validation. It is derived from the initial one-to-many structure by removing mappings where a grapheme corresponds to multiple phonemes, retaining unique and unambiguous associations. The following refinement rules are then applied to ensure the lexicon's quality and accuracy.

\begin{enumerate}

  
    
    
  


  \item \textbf{Consecutive Vowels Check}: If two vowels appear consecutively in a phoneme sequence, the following actions are taken:   

  \begin{itemize}

    \item Identical consecutive vowels are reduced to a single occurrence. 

    \item Non-identical consecutive vowels result in discarding the entire grapheme-phoneme pair, as such combinations violate Persian phonological rules.

  \end{itemize}

  \item \textbf{Syllable Structure Validation}: Persian syllables typically adhere to one of three patterns: CV (consonant-vowel), CVC (consonant-vowel-consonant), or CVCC (consonant-vowel-consonant-consonant). Each phoneme sequence is validated against these patterns, and non-conforming sequences are discarded.
  

   \item \textbf{Validation of Always-Pronounced Graphemes}: Certain graphemes in Persian are consistently pronounced with a specific phoneme. For instance, a grapheme corresponding to the phoneme "m" must always appear in a predictable sequence. Phoneme sequences are checked to ensure the correct order of these graphemes. If a required grapheme is absent or misordered, the sequence is removed. This step ensures proper representation of graphemes that should always maintain a fixed phonetic correspondence.


  \item \textbf{Final Letter Validation}: Based on the final letter of each grapheme word, the corresponding phoneme word's ending is examined. If the phoneme word contains characters related to Kasre Ezafe at the end, the entire phoneme word is discarded. This refinement contributes to maintaining consistency between the phonetic and orthographic representations of word endings.


  \item \textbf{Frequency-Based Filtering}: A frequency threshold is applied to grapheme-phoneme pairs to eliminate mappings that are infrequent and potentially unreliable. This step ensures the lexicon prioritizes common and accurate mappings.


  \item \textbf{Homograph Filtering}: To address homographs, the frequency distribution of phoneme words corresponding to a grapheme word is analyzed. If the frequency of the most common phoneme significantly exceeds that of the second most common phoneme, the higher-frequency phoneme is retained, while others are discarded as errors. Conversely, if the top two phonemes have similar frequencies, indicating a homograph, the grapheme is excluded from the one-to-one lexicon and moved to the one-to-many lexicon. This approach leverages the reliability of the phone recognition model while acknowledging the challenges of automatic homograph disambiguation. By excluding homographs from the one-to-one lexicon, the resulting dataset maintains high accuracy and reliability.

\end{enumerate}

By applying the aforementioned refinement rules, three key outputs are generated:


\begin{enumerate}

  \item \textbf{One-to-One Lexicon}: A refined dictionary of one-to-one grapheme-phoneme mappings, directly applicable for G2P tasks.

  \item \textbf{One-to-Many Dictionary}: A distinct dictionary that includes homograph pairs and cases where a single grapheme corresponds to multiple phonemes. This resource can be utilized for further analysis or tasks requiring homograph handling.

  \item \textbf{Unmapped Graphemes}: A list of graphemes that failed to map to any phoneme sequence. Such cases typically arise due to spelling errors or the exceptionally low frequency of the grapheme within the dataset. These unmapped graphemes offer valuable insights into model inaccuracies and potential areas for improvement.

\end{enumerate}

\subsection{Sentence-Level Validation and Corrections}


Following post-alignment refinement, sentence-level validation is conducted to further assess the quality of grapheme-phoneme pairs. The first step involves discarding any sentences that fail the alignment process, ensuring that only those with successful grapheme-phoneme word alignments proceed to further analysis. Next, each grapheme word within the retained sentences is matched against its corresponding phoneme word from the one-to-one lexicon generated during the refinement process. If a discrepancy is found, the phoneme word in the sentence is replaced with the correct version from the lexicon.


During these replacements, special attention is given to preserving the Kasre Ezafe when present. Specifically, if a phoneme in the sentence includes Kasre Ezafe and is subject to replacement, the Kasre Ezafe is retained, while the phoneme itself is substituted. This step is crucial as prior models for Persian have exhibited low accuracy in Kasre Ezafe prediction, whereas the proposed phoneme recognition model demonstrates significantly improved performance in this regard. By maintaining accurate Kasre Ezafe placement, the integrity of the final phoneme sequence is ensured.


The final stage of sentence-level validation involves calculating the Word Error Rate (WER) between the original grapheme sentence and the grapheme sequence predicted by the speech-to-grapheme model. If the WER is below 5 \%, the sentence is accepted without further modification. When the WER falls between 5 and 30 \%, a check is performed to determine if any phoneme replacements were made in the preceding correction step. If replacements were made, the sentence is accepted; if no changes occurred, the sentence is discarded. Sentences with a WER greater than 30 \% are discarded, regardless of any modifications. This WER-based evaluation ensures that only high-quality grapheme-phoneme pairs are retained.


The resulting parallel dataset, consisting of grapheme-phoneme sentence pairs, demonstrates superior quality, particularly in handling Kasre Ezafe and homographs. The phoneme recognition model's improved accuracy in handling Kasre Ezafe significantly enhances its preservation compared to previous models. Furthermore, homographs, excluded from the one-to-one lexicon, retain their original phonemic representations, leading to superior processing accuracy in homographs relative to prior Persian G2P datasets.


The subsequent section introduces a sequence-to-sequence model trained on this dataset, designed to generate phoneme sequences from grapheme input, offering a more precise solution for Persian G2P conversion.

\section{Experiments}
\label{sec:experiments}


All experiments were conducted on a single Quadro RTX 6000 GPU. As outlined earlier, two models—speech-to-grapheme and speech-to-phoneme—were trained using 500 hours of high-quality Deepmine Persian speech dataset~\cite{deepmine2018odyssey, deepmine2019asru}. Both models utilized the Fast Conformer architecture due to its efficiency and effectiveness in speech-processing tasks. These models were subsequently applied to a speech-text dataset containing 208,000 pairs, generating corresponding phoneme and grapheme sequences for each speech sample.


Two standard metrics, Word Error Rate (WER) and Phoneme Error Rate (PER), were employed to assess the performance of the models and experiments. WER quantifies the percentage of words incorrectly predicted, while PER measures the accuracy of phoneme sequences. These metrics were used consistently across all experiments to ensure robust and comparable evaluations.


As previously described, the application of linguistic refinement rules, detailed in~\ref{subsec:refinement_section}, played a pivotal role in enhancing the predicted sentence-level grapheme-phoneme pairs. Without these refinements, the output comprised 97,852 valid pairs. Following the implementation of the refinement rules, the number of valid pairs increased by 36,437, resulting in a total of 134,289 pairs. This increase demonstrates the effectiveness of~\ref{subsec:refinement_section} in improving the quality and coverage of the dataset, which subsequently served as a robust foundation for constructing the lexicon used in training and evaluation tasks.

\subsection{Word-level Experiment}


This experiment assessed the quality of lexicons employed for G2P conversion at the word level. A transformer-based G2P model was trained using two distinct lexicons: the eSpeak lexicon and the AutoG2P-generated lexicon. The comparative analysis highlighted the superior quality of the one-to-one grapheme-to-phoneme lexicon generated by AutoG2P, demonstrating its effectiveness in improving G2P conversion accuracy.

\subsubsection*{Comparison of Lexicon Quality}


In this analysis, various token-to-parameter ratios were explored to identify the optimal configuration for the transformer model. Ratios ranging from 20 to downward were evaluated for both datasets. Extensive experimentation determined the most effective configuration for each dataset, as detailed below.


The transformer model employed in this experiment featured eight attention heads and a feed-forward layer with a dimension of 256. The encoder and decoder consisted of two layers, with an embedding size of 128. The input and output dimensions correspond to the number of unique grapheme and phoneme tokens in the dataset. The model, comprising 691k trainable parameters, was implemented using PyTorch. The Adam optimizer with a learning rate of 1e-4 was utilized, and cross-entropy loss was adopted as the objective function. Character-level tokenizers were applied for both grapheme (input) and phoneme (output) sequences.


A subset of 4,000 words from the word-level lexicon was reserved for evaluating the lexicon quality, with each entry manually reviewed to ensure accuracy. Two identical transformer models, one using the eSpeak lexicon and the other using the AutoG2P lexicon (excluding the test set), were trained.


The reported results in Table~\ref{tab:transformer_comparison} revealed a marked improvement when the generated AutoG2P lexicon was utilized. The transformer trained on the eSpeak lexicon achieved a WER of 79.24\% and a PER of 25.04\%. In contrast, the model trained on the AutoG2P lexicon achieved a WER of 33.17\% and a PER of 5.95\%. These findings confirm the superior quality of the AutoG2P lexicon in supporting G2P tasks.

\begin{table}[!t]
    \renewcommand{\arraystretch}{1.3}
    \centering
    \caption{Comparison of Word and Phoneme Error Rates for Transformer Models Trained on eSpeak and AutoG2P Lexicons, with Words as Input and Output.}
    \setlength\tabcolsep{12pt}
    \begin{tabular}{ l | c | c }
        \toprule
        \toprule
        \textbf{Model}        & \textbf{WER (\%)} & \textbf{PER (\%)} \\
        \midrule
        Transformer (eSpeak Lexicon)        & 79.24         & 25.04 \\
        \midrule
        Transformer (AutoG2P Lexicon)       & 33.17         & 5.95 \\
        \bottomrule
        \bottomrule
    \end{tabular}
    \label{tab:transformer_comparison}
\end{table}

\subsection{Sentence-Level Experiments}


This section presents two sentence-level experiments that illustrate the effectiveness of the proposed approach in addressing complex linguistic phenomena. Both experiments were conducted using a common test set of 3,000 sentence-level grapheme-phoneme pairs, which were generated by the AutoG2P model and subsequently reviewed and corrected by linguistic experts to ensure accuracy.

\subsubsection*{Enhancements in the eSpeak Model}


The first experiment evaluates the impact of integrating the AutoG2P-generated lexicon into the eSpeak G2P model, highlighting performance improvements. A comparison was performed between the baseline eSpeak model and an enhanced version that incorporated the AutoG2P lexicon. The baseline eSpeak model achieved a WER of 40.29\% and a PER of 9.30\%. Upon adding the AutoG2P lexicon, the improved eSpeak model achieved the WER of 34.87\% and the PER of 8.09\%. These results underscore the efficacy of the AutoG2P lexicon in augmenting the performance of pre-existing G2P systems (see Table \ref{tab:espeak_autog2p_comparison}).

\subsubsection*{Scalability and Effectiveness Evaluation with T5}


The second experiment demonstrates the scalability and cost-effectiveness of the proposed approach for generating high-quality G2P data, with a focus on addressing advanced linguistic phenomena such as homograph resolution and Kasre Ezafe prediction, which require contextual understanding of between-word relationships.


A character-level T5-based model, consisting of 3.7 million trainable parameters, was trained on the AutoG2P-generated sentence-level lexicon to handle these challenges. As demonstrated in Table~\ref{tab:espeak_autog2p_comparison}, the model exhibited a significant improvement in performance compared to the eSpeak model, achieving a WER of 7.7\% and a PER of 1.8\%. 


The results validate the scalability and practicality of the proposed approach in generating high-quality G2P data, substantially reducing the dependence on labor-intensive manual annotation processes. Furthermore, the scalability of the data generation pipeline facilitates the creation of large-scale datasets, enabling the training of more advanced models. This advancement paves the way for achieving state-of-the-art performance in G2P tasks through end-to-end frameworks.

\begin{table}[!t]
    \renewcommand{\arraystretch}{1.3}
    \centering
    \caption{Word and Phoneme Error Rates for eSpeak, Improved eSpeak (with AutoG2P Lexicon), and AutoG2P (T5-based) on the Sentence-Level Test Set, with Sentences as Input and Output.}
    \setlength\tabcolsep{12pt}
    \begin{tabular}{ l | c | c }
        \toprule
        \toprule
        \textbf{Model}        & \textbf{WER (\%)} & \textbf{PER (\%)} \\
        \midrule
        eSpeak                                  & 40.29     & 9.30 \\
        \midrule
        Improved eSpeak (with AutoG2P Lexicon)  & 34.87     & 8.09 \\ 
        \midrule
        AutoG2P (T5-based)                      & 7.70      & 1.80 \\
        \bottomrule
        \bottomrule
    \end{tabular}
    \label{tab:espeak_autog2p_comparison}
\end{table}

\subsection{Qualitative Analysis}

\begin{table}[!t]
    \renewcommand{\arraystretch}{1.3}
	\centering
	\caption{Sample Grapheme and Phoneme Outputs from eSpeak and AutoG2P models. Each sample shows the grapheme (input word) followed by phoneme predictions from eSpeak and AutoG2P. Text highlighted in \textcolor{orange}{orange} indicates errors in handling Kasre Ezafe, which our model successfully addresses. \textcolor{red}{Red} text shows the correct handling of homographs by our model, while \textcolor{green! 45! black}{green} indicates incorrect outputs generated by the baseline.}
	\begin{tabular}{ l | l }
		\toprule
        \toprule
		\multicolumn{2}{ c }{\RL{بسيارند بی خوابانی چون من هر‌يک در کنج خلوت خويش}} \\
        \midrule
		\textbf{Translation} & There are many insomniacs like me, each in the solitude of their own corner. \\
        \midrule
		\textbf{Label}   & besiyArand bixAbAni Con man haryek dar konje xalvate xiS \\
        \midrule
		\textbf{eSpeak (Phoneme)}   & besiyArand bixAbAni Con man haryek dar konj xalvat xiS \\
        \midrule
		\textbf{AutoG2P (Phoneme)}  & besiyArand bixAbAni Con man haryek dar konj\textbf{\textcolor{orange}{e}} xalvat\textbf{\textcolor{orange}{e}} xiS \\
        \midrule
        \midrule
		\multicolumn{2}{ c }{\RL{کابل پايتخت افغانستان است}}\\
        \midrule
		\textbf{Translation}   & Kabul is the capital of Afghanistan. \\
        \midrule
		\textbf{Label}   & kAbol pAyetaxte *afqAnestAn *ast \\
        \midrule
		\textbf{eSpeak (Phoneme)}   & kAbl pAytaxt *afqAnestAn *ast \\
        \midrule
		\textbf{AutoG2P (Phoneme)}  & kAb\textbf{\textcolor{red}{o}}l pAyetaxt\textbf{\textcolor{orange}{e}} *afqAnestAn *ast \\
        \midrule
        \midrule
		
		\multicolumn{2}{ c }{\RL{آيا کتاب پيرمرد و دريا را خوانده‌ای؟}} \\
        \midrule
		\textbf{Translation}   & Have you read the book The Old Man and the Sea? \\
        \midrule
		\textbf{Label}   & *AyA ketAbe piremard va daryA rA xAnde*i? \\
        \midrule
		\textbf{eSpeak (Phoneme)}   & \textcolor{green! 45! black}{*A*i*A} ketAb pirmard va dari*A rA xAnde*i? \\
        \midrule
		\textbf{AutoG2P (Phoneme)}  & *AyA ketAb\textbf{\textcolor{orange}{e}} piremard va daryA rA xAnde*i? \\
        \midrule
        \midrule
		
		\multicolumn{2}{ c }{\RL{تو بايد روی بيان خودت کار کنی}} \\
        \midrule
		\textbf{Translation}   & You need to work on your expression. \\
        \midrule
		\textbf{Label}   & to bAyad ruye bayAne xodet kAr koni \\
        \midrule
		\textbf{eSpeak (Phoneme)}   & to bAyad ruye bayAn xodat kAr koni \\
        \midrule
		\textbf{AutoG2P (Phoneme)}  & to bAyad ruye bayAn\textbf{\textcolor{orange}{e}} xodat kAr koni \\
        \midrule
        \midrule
		
		\multicolumn{2}{ c }{\RL{اگه خواستن بيان بگو عجله کنن لطفاً}} \\
        \midrule
		\textbf{Translation}   & If they want to come, please tell them to hurry. \\
        \midrule
		\textbf{Label}   & *age xAstan biyAn begu *ajale konan lotfan \\
        \midrule
		\textbf{eSpeak (Phoneme)}   & *age xAstan bayAn begu *ajale konan lotfan \\
        \midrule
		\textbf{AutoG2P (Phoneme)}  & *age xAstan b\textbf{\textcolor{red}{i}}yAn begu *ajale konan lotfan \\
        
        \bottomrule
        \bottomrule
	\end{tabular}
	
	\label{tab:grapheme_phoneme_examples}
\end{table}


In addition to the quantitative evaluation, a qualitative analysis was conducted by examining selected sentence-level outputs generated by the proposed model. This analysis emphasizes the accuracy and fluency of the model’s predictions, particularly in handling complex grapheme-phoneme alignments and syntactic structures. Representative examples are presented in Table~\ref{tab:grapheme_phoneme_examples}, offering a direct comparison between the outputs of the proposed AutoG2P model and the baseline eSpeak G2P model.


The results of these experiments underscore the superior performance of the AutoG2P model and its derived lexicon in both word-level and sentence-level tasks. The improvements are evident not only in quantitative metrics such as WER and PER but also through qualitative assessments, particularly in addressing intricate linguistic challenges like homographs and Kasre Ezafe.


This study demonstrates that the proposed AutoG2P framework is efficient, scalable, and highly effective for Persian grapheme-to-phoneme conversion. By enabling the generation of large, high-quality datasets, the approach supports the development of more advanced, specialized models capable of achieving state-of-the-art results. These findings establish a robust foundation for further research and innovation in Persian G2P systems.

\section{Conclusions}
\label{sec:conclusions}


This study addressed the challenges associated with Grapheme-to-Phoneme (G2P) conversion for Persian, a language characterized by unique linguistic complexities, including Kasre Ezafe, inconsistent usage of half-spaces, and the divergence between formal and informal language forms. To address these issues, we proposed a novel framework for automatically generating high-quality sentence-level G2P datasets using paired speech and grapheme data. This corpus facilitated the training of a T5-based model, demonstrating the efficacy of the proposed approach even with a relatively modest dataset size.

The experimental results underscore the utility of leveraging sentence-level data to resolve linguistic ambiguities inherent to Persian and other low-resource languages. This framework represents a significant step forward in addressing G2P challenges in Persian, with implications for improving the quality of Text-to-Speech (TTS) and Automatic Speech Recognition (ASR) systems. 

Future research directions include the expansion of the dataset to encompass a broader and more diverse range of sentence-level data, as well as the exploration of more sophisticated modeling approaches. These advancements are anticipated to enhance the accuracy and robustness of G2P conversion further, facilitating the development of more advanced speech-processing applications.

\section*{Acknowledgments}


This research was conducted by the Speech Processing Group at the Part AI Research Center in Iran. It forms part of the center’s broader efforts to advance the field of speech technology in alignment with its strategic objectives.

\bibliography{references}

\end{document}